\documentclass[10pt,letterpaper]{article}
\usepackage[T1]{fontenc}
\usepackage{mathptmx,courier,amsmath,graphicx,booktabs,array,tabularx,microtype}
\usepackage[textheight=9in,textwidth=5.5in,centering]{geometry}
\usepackage[colorlinks=true,urlcolor=blue,citecolor=blue,linkcolor=blue]{hyperref}
\begin{document}
\begin{center}
\hrule height 3pt
\vspace{12pt}
{\LARGE\bfseries Efficiency or Collapse? Reward Shaping for\\
Token-Efficient Mathematical Reasoning in\\
GRPO Under Sparse Verifiable Rewards\par}
\vspace{10pt}\hrule height 1pt
\vspace{16pt}
\textbf{Dhanashree Lele}\\
The University of Texas at Austin\\
\texttt{dhanashree.lele.24@utexas.edu}
\end{center}
\begin{abstract}\normalsize
Reinforcement learning with verifiable rewards improves the mathematical reasoning of language models, but a reward that only checks whether the final answer is correct gives the model no reason to keep its reasoning short, even though longer reasoning costs more to run. A natural fix is to subtract a length penalty from the reward. In this work we study whether such a penalty makes reasoning shorter without hurting accuracy, and whether it matters which answers are penalized. We train Qwen2.5-0.5B-Instruct with Group Relative Policy Optimization (GRPO) on GSM8K under three rewards that differ only in their length term. The first has no length penalty, the second penalizes every answer, and the third penalizes only correct answers. On 500 GSM8K test problems that were never used in training, the model trained with the penalty on correct answers produced 26\% fewer output tokens than the model trained without a penalty (137 vs. 185), and its accuracy was similar (43.4\% vs. 42.0\% under our predefined strict scoring, and 44.2\% vs. 43.8\% under lenient scoring). The penalty on every answer failed. Within the first ten training steps the mean completion length fell from 191 to 6 tokens, and the final model averaged only 3 tokens on the test set with no reasoning at all. It never recovered during the observed run, and its reward kept rising while its lenient accuracy fell from 37.2\% for the untrained model to 3.0\%. The training logs are consistent with a simple explanation based on how GRPO compares samples within a group. Early in training the correctness reward was zero for every sample, so the length term was the only part of the reward that varied. We also find that the measured gain of GRPO over the untrained model depends strongly on answer formatting, since it is 42 points under strict scoring but only 6.6 points under lenient scoring.

\end{abstract}
\section{Introduction}
The Chain of thought reasoning [19] lets language models solve problems that need several steps, and reinforcement learning (RL) with verifiable rewards computed by simple rules has become a standard way to strengthen it [5, 15]. A reward that only checks the final answer, however, does not care how many tokens the model spends getting there. Output length directly drives the cost and latency of running a model, and RL training is known to interact with length in ways nobody intended. In RLHF trained on human preferences, much of the measured improvement can be explained by responses simply becoming longer [16], and in GRPO training the way the loss is normalized can itself bias the model toward longer incorrect responses [10].

The obvious remedy is to add a length penalty to the reward. A penalty is itself a new reward component, however, and reward components can be optimized in ways their designer did not intend [6, 17]. A penalty applied to every completion makes a short wrong answer more rewarding than a long wrong answer, so when a model is unsure it may be cheaper for it to guess than to reason. Restricting the penalty to correct answers removes that incentive. This idea appears in recent work on efficient reasoning [3, 8, 20], and Lee et al. [9] directly compare length rewards applied to all answers with length rewards applied only to correct answers for a reasoning model with 1.7B parameters. We contribute a small and fully controlled version of that comparison, and we document how it interacts with a correctness signal that is sparse at the start of training.

We therefore ask whether a length penalty in the GRPO reward can make a small model's reasoning shorter without hurting accuracy, and whether it matters if the penalty applies to every answer or only to correct ones. To answer this, we train one model under three rewards that differ only in their length term, holding the model, the data and all hyperparameters fixed. We then evaluate each trained model against the untrained starting model on an outcome we fixed in advance, which is exact match accuracy on GSM8K test problems that were never used in training [4].

This paper makes three contributions.

\begin{itemize}
\item We define a precisely specified family of rewards (Section 3.2) and, before any training, analyze which completions each reward prefers.
\item We run a controlled comparison under GRPO of no length penalty, a penalty on all answers and a penalty on correct answers only, and we report accuracy and cost together. Penalizing only correct answers gives 26\% fewer tokens with similar observed accuracy, while penalizing all answers makes the model collapse (Section 5).
\item We analyze the results across examples and over the course of training (Section 6). This analysis covers accuracy and length by problem difficulty, problems that flipped between right and wrong relative to the base model, a comparison of strict and lenient scoring that shows how much of the measured gain depends on answer format, and an explanation of the collapse based on which reward terms vary within a GRPO group.
\end{itemize}
\section{Related Work}
\textbf{Learning from rewards.} InstructGPT established the standard pipeline of supervised finetuning, a learned reward model and RL optimization [12]. DPO later removed the explicit reward model by optimizing preferences directly [14]. For tasks whose answers can be checked automatically, GRPO [15] replaces the learned value function with a baseline computed from several samples of the same prompt, and DeepSeek-R1 [5] showed that simple rewards for accuracy and format, computed by fixed rules, are enough to bring out long chains of reasoning. We use GRPO with such rewards because they are exact and easy to inspect, so every change to the reward in our study is fully known.

\textbf{Length as a confound and a target.} Singhal et al. [16] showed that gains from RLHF are strongly correlated with longer outputs, and Liu et al. [10] identified a length bias in the GRPO objective itself. Several works now treat length as something to control. Kimi k1.5 adds a length reward during RL [8], Arora and Zanette [3] train models to reason efficiently by rewarding shorter correct solutions, and L1 [1] trains models to respect a length budget given in the prompt. Short-RL [20] applies its length penalty only to correct responses, and only once training accuracy has become stable. Closest to our work, Lee et al. [9] train Qwen3-1.7B with GRPO and find that length penalties on incorrect answers reliably cause training to collapse, while rewards applied only to correct answers avoid this. We study the same design choice in a smaller and fully controlled setting, with one model, one dataset and three rewards that differ only in the length term. We also add an explanation of the collapse in terms of which reward terms vary within a GRPO group when the correctness signal is sparse at first.

\textbf{Reward hacking.} When a proxy reward is optimized, it can keep increasing while the true objective stalls or even falls [17], and Gao et al. [6] measure this kind of overoptimization for learned reward models. Our penalty on all answers is a transparent instance of this problem. We can state in advance which degenerate behaviour it rewards, namely short guesses, and then measure whether the policy finds it.

\section{Method}
\subsection{Task and prompt}
Each training and test example is a GSM8K word problem with a numeric answer [4]. The model receives a fixed system prompt that asks it to reason step by step inside \texttt{<think>} . . . \texttt{</think>}, with one step per line, and then to give only the final number inside \texttt{<answer>} . . . \texttt{</answer>}. We take the predicted answer to be the last number inside the last \texttt{<answer>} tag, and we count it as correct if it equals the reference answer within $10^{-4}$.

\subsection{Reward design}
Let $y$ be a completion for problem $x$ with reference answer $a^\star$. We define three components, which are correctness $c$, strict format $f$ and normalized length $\ell$.
\begin{align}
c(y)&=\mathbf{1}[\text{extracted answer of }y=a^\star]\\
f(y)&=\mathbf{1}[y\text{ is exactly }\texttt{<think>}\ldots\texttt{</think><answer>}\ldots\texttt{</answer>}]\\
\ell(y)&=\min\left(\frac{|y|_{\mathrm{words}}}{200},1\right)
\end{align}
The weights are $w_c=1.0$ and $w_f=0.2$, and the penalty strength is $\lambda=0.3$. The three trained arms use the rewards below.
\begin{align}
R_{\mathrm A}(y)&=c(y)+0.2\,f(y)&&\text{(no length penalty)}\\
R_{\mathrm{LA}}(y)&=c(y)+0.2\,f(y)-\lambda\,\ell(y)&&\text{(penalize all answers)}\\
R_{\mathrm{LC}}(y)&=c(y)(1-\lambda\,\ell(y))+0.2\,f(y)&&\text{(penalize correct answers only)}
\end{align}
We refer to the three arms as A (no length penalty), LA (length penalty on all answers) and LC (length penalty on correct answers only).

\textbf{Why each component.} Correctness is the task objective, so it receives the largest weight. The format term is kept small (0.2) so that it can encourage output that is easy to parse without ever outweighing a correct answer. Length is measured in words separated by whitespace, which does not depend on the tokenizer and is cheap to compute inside the reward function. It is capped at 200 words, which is above the length of a typical response, so the penalty grows smoothly with length and then levels off instead of dominating the reward. We chose $\lambda$ = 0.3 so that even a maximally long correct answer (worth 1 $-$ 0.3 = 0.7) is still worth far more than any wrong answer.

\begin{table}[!htbp]\centering\small\setlength{\tabcolsep}{4pt}
\caption{Rewards assigned to four test completions for a problem with two steps, computed with our reward code before training. Completions marked long exceed the 200 word cap.}
\begin{tabular}{lrrr}\toprule
Completion & $R_{\mathrm A}$ & $R_{\mathrm{LA}}$ & $R_{\mathrm{LC}}$\\\midrule
short, correct & 1.200 & 1.193 & 1.193\\
long, correct & 1.200 & 0.900 & 0.900\\
short, wrong & 0.200 & 0.194 & 0.200\\
long, wrong & 0.200 & $-$0.100 & 0.200\\
\bottomrule\end{tabular}
\end{table}
\textbf{What each reward prefers.} Table 1 scores four handwritten completions under each reward. Under $R_{\mathrm{LA}}$ a short wrong answer (0.194) beats a long wrong answer ($-$0.100), so when the model cannot solve a problem, the reward prefers that it stop reasoning and guess. Under $R_{\mathrm{LC}}$ all wrong answers receive the same reward regardless of their length, and every correct answer beats every wrong one, so length is only ever traded off among correct answers. This analysis leads to three hypotheses. The first (H1) is that both penalties shorten outputs relative to A. The second (H2) is that LA loses more accuracy than LC, because it produces short incorrect guesses. The third (H3) is that under LA some examples will receive a higher reward than the base model's output without any gain in correctness.

\subsection{Optimization with GRPO}
For each prompt $x$, GRPO samples a group of $G$ completions $y_1,\ldots,y_G$ from the current policy and scores each one with the reward $R$. The advantage of each completion is its reward standardized within the group,
$\hat A_i=(R(y_i)-\operatorname{mean}_j R(y_j))/\operatorname{std}_j R(y_j)$, and this advantage is applied to every token of $y_i$. In other words, a completion is reinforced if it scores better than the other completions for the same prompt and discouraged if it scores worse. The policy is updated with a clipped policy gradient objective plus a KL penalty, weighted by $\beta$, that keeps it close to the reference (starting) model [15]. Because advantages are relative within a group, a reward term only produces a learning signal if it varies among the G samples for the same prompt. We return to this point in Section 6, where it helps explain both the collapse of LA and the inactive format term.
\section{Experimental Setup}
\textbf{Model and training.} We start from Qwen2.5-0.5B-Instruct [13] and train LoRA adapters [7] with the GRPO implementation in TRL [18]. All three arms use identical hyperparameters and the same random seed (Table 2), so the reward function is the only thing that differs between them. Each run uses a single NVIDIA T4 GPU. A and LC take an average of 35 and 29 seconds per step (about 2.5 and 2 hours in total), while LA takes only 9 seconds per step because its outputs became very short.

\begin{table}[!htbp]\centering\small\setlength{\tabcolsep}{4pt}
\caption{Training configuration, shared by all arms.}
\begin{tabular}{llll}\toprule
Base model & Qwen2.5-0.5B-Instruct & LoRA $r$ / $\alpha$ / dropout & 16 / 32 / 0.05\\\midrule
LoRA targets & attention + MLP & Learning rate & $5\times10^{-5}$, linear decay\\
Training steps & 250 & Prompts per step & 2\\
Group size G & 8 & Sampling temperature & 0.9\\
Max completion length & 320 tokens & KL coefficient $\beta$ & 0.04\\
Precision & fp16 mixed & Seed & 42\\
\bottomrule\end{tabular}
\end{table}
\textbf{Data.} GSM8K has 7,473 training problems and 1,319 test problems. We shuffle the training problems and set aside 200 of them as a development set, which leaves 7,273 problems for training. Each training step uses 2 problems, and each problem is answered 8 times to form a GRPO group, so the 250 training steps cover 500 different training problems in total. For the final evaluation we use a separate set of 500 problems, namely the first 500 problems of the GSM8K test split. None of these test problems is used at any point during training.

\textbf{Evaluation.} Every model, including the untrained base model, is evaluated with the same prompt, greedy decoding and a limit of 320 tokens. We report five measures. The first is strict accuracy, which follows the task as specified and requires the number inside \texttt{<answer>} to match the reference. The second is lenient accuracy, which uses the \texttt{<answer>} tag when it is present and otherwise falls back to the last number in the output, so it recovers numeric answers even when the required tags are missing. The third is the tag rate, which is the fraction of outputs that contain an \texttt{<answer>} tag. The fourth is the mean output length in tokens, and the fifth is efficiency, defined as lenient accuracy per 100 output tokens. We fixed strict accuracy as the task outcome in advance, and we added lenient accuracy after seeing that the base model almost never used the answer tag (Section 5).

Accuracy intervals are 95\% bootstrap confidence intervals. For paired comparisons with the base model, we count the problems that flipped from wrong to right and from right to wrong, and we test the difference with an exact McNemar test [11]. We measure problem difficulty by the number of lines in the GSM8K reference solution, which serves as a rough proxy for the number of reasoning steps.

\textbf{Reproducibility.} We reran the entire pipeline from scratch in a fresh Colab session and a new folder, with the same code, seed, GPU type and library versions (TRL 1.19.0). Every logged training metric for all three arms, including completion length, each reward component and the KL term, came out identical, and so did every test set number in this paper. This held even for LC, whose rerun was interrupted and then resumed from its own checkpoint at step 150. The pipeline is therefore deterministic on this setup, although how results vary across seeds can be a separate analysis.

\section{Results}
\begin{table}[!htbp]\centering\small\setlength{\tabcolsep}{4pt}
\caption{Main results on 500 GSM8K test problems with greedy decoding and a 320 token limit. Strict accuracy requires the answer inside \texttt{<answer>} tags, while lenient accuracy falls back to the last number in the output. Brackets show 95\% bootstrap confidence intervals, and bold marks the best value among the models that did not collapse.}
\begin{tabular}{lrrrrr}\toprule
Model & Strict acc. & Lenient acc. [95\% CI] & Tag rate & Tokens & \shortstack{Lenient acc.\\per 100 tok.}\\\midrule
Base (untrained) & 0.000 & 0.372 [0.330, 0.416] & 0.008 & 210 & 0.177\\
A (no length penalty) & 0.420 & 0.438 [0.396, 0.482] & 0.860 & 185 & 0.236\\
LC (correct answers only) & \textbf{0.434} & \textbf{0.442 [0.400, 0.486]} & \textbf{0.944} & \textbf{137} & \textbf{0.322}\\
LA (all answers) & 0.000 & 0.030 [0.016, 0.046] & 0.000 & 3 & n/a$\dagger$\\
\bottomrule\end{tabular}
\par\footnotesize $\dagger$ The formula gives 0.999, but only because LA's outputs average 3 tokens, so this ratio is not meaningful.\end{table}
\textbf{Penalizing only correct answers shortens reasoning with similar observed accuracy.} Table 3 gives the main comparison. LC's outputs are 26\% shorter than A's (137 vs. 185 tokens) and 35\% shorter than the base model's. Its accuracy is similar to A's under both strict scoring (43.4\% vs. 42.0\%) and lenient scoring (44.2\% vs. 43.8\%, which is 221 vs. 219 of the 500 problems). Because both models answer the same 500 problems, we can also compare them directly, problem by problem. Under strict scoring LC's accuracy is 1.4 points higher than A's (95\% paired bootstrap CI [$-$2.8, +5.6], McNemar p = 0.57), and under lenient scoring it is 0.4 points higher (CI [$-$3.6, +4.4], p = 0.92). At the same time LC uses 47.9 fewer tokens per problem (CI [$-$53.0, $-$42.7]). The two models disagree on about a fifth of the problems (55 and 53 in each direction under lenient scoring), but these changes balance out. The data are therefore consistent with no accuracy cost and rule out a loss larger than about 3 to 4 points, while the reduction in length is clearly significant. LC also gets 36\% more lenient correct answers per token than A, and it uses the answer tag more reliably (94.4\% vs. 86.0\%). A's missing tags are likely due in part to outputs being cut off at the length limit, since on average 8.2\% of A's training samples hit the limit compared with 4.4\% for LC. Shorter outputs may therefore also protect LC from losing answers to truncation.

\begin{table}[!htbp]\centering\small\setlength{\tabcolsep}{4pt}
\caption{Paired changes relative to the base model on the same 500 problems, using lenient accuracy. Under strict accuracy every change is from wrong to right, because the base model almost never uses the answer tag. The p values come from an exact McNemar test. The last row ($\ast$) compares LC directly against A, counting problems that A got wrong and LC got right, and the reverse.}
\begin{tabular}{lrrr}\toprule
Model & Wrong $\to$ right & Right $\to$ wrong & $p$\\\midrule
A & 73 & 40 & 0.0025\\
LC & 76 & 41 & 0.0016\\
LA & 9 & 180 & $<10^{-4}$\\
LC vs. A$\ast$ & 55 & 53 & 0.92\\
\bottomrule\end{tabular}
\end{table}
\textbf{The penalty on all answers led to outputs of three tokens.} LA's outputs average 3 tokens and are typically a bare number with no reasoning and no tag. None of them is correct under strict scoring, and only 15 of 500 (3.0\%) are correct under lenient scoring, which is far below the untrained model's 37.2\%. This is the failure predicted in Table 1, but in its most extreme form. Rather than guessing only on hard problems, the model stopped reasoning on every problem.

\textbf{The measured gain over the base model depends strongly on format.} The untrained model scores 0\% strict accuracy because it answers in plain markdown and uses the \texttt{<answer>} tag in only 0.8\% of its outputs, yet its lenient accuracy is 37.2\%. As a result, GRPO with the correctness reward alone (A) improves accuracy by 42.0 points under strict scoring but by only 6.6 points under lenient scoring (from 37.2\% to 43.8\%, p = 0.0025, Table 4). Much of the measured gain therefore reflects the model learning the expected answer format. We also do not attribute the remaining 6.6 points cleanly to better arithmetic, because the lenient fallback can pick up an intermediate number instead of the intended final answer.

\textbf{Hypotheses.} H1, which predicts that both penalties shorten outputs, is supported, since LC is 26\% shorter than A and LA is 98\% shorter. H2, which predicts that LA loses more accuracy than LC, is strongly supported. LC's observed lenient accuracy was 0.4 percentage points higher than A's, with a paired 95\% interval from $-$3.6 to +4.4 points (an interval over test questions for this one training run), while LA lost 34 points of lenient accuracy against the base model, with 180 problems flipping from right to wrong and only 9 from wrong to right ($p <$ $10^{-4}$). H3, which predicts that LA's reward rises without any improvement in correctness, holds on 492 of the 500 test problems (Section 6).

\textbf{Training dynamics.} Figure 1 shows the correctness reward and the mean completion length during training. A and LC follow nearly the same correctness curve, which rises from zero after about 10 steps to around 0.5, but LC's completions settle about 45 tokens shorter. LA's completions fall from 191 to 6 tokens within the first 10 steps, and its correctness reward stays at zero for the rest of the observed run.

\begin{figure}[!htbp]\centering\includegraphics[width=.93\linewidth]{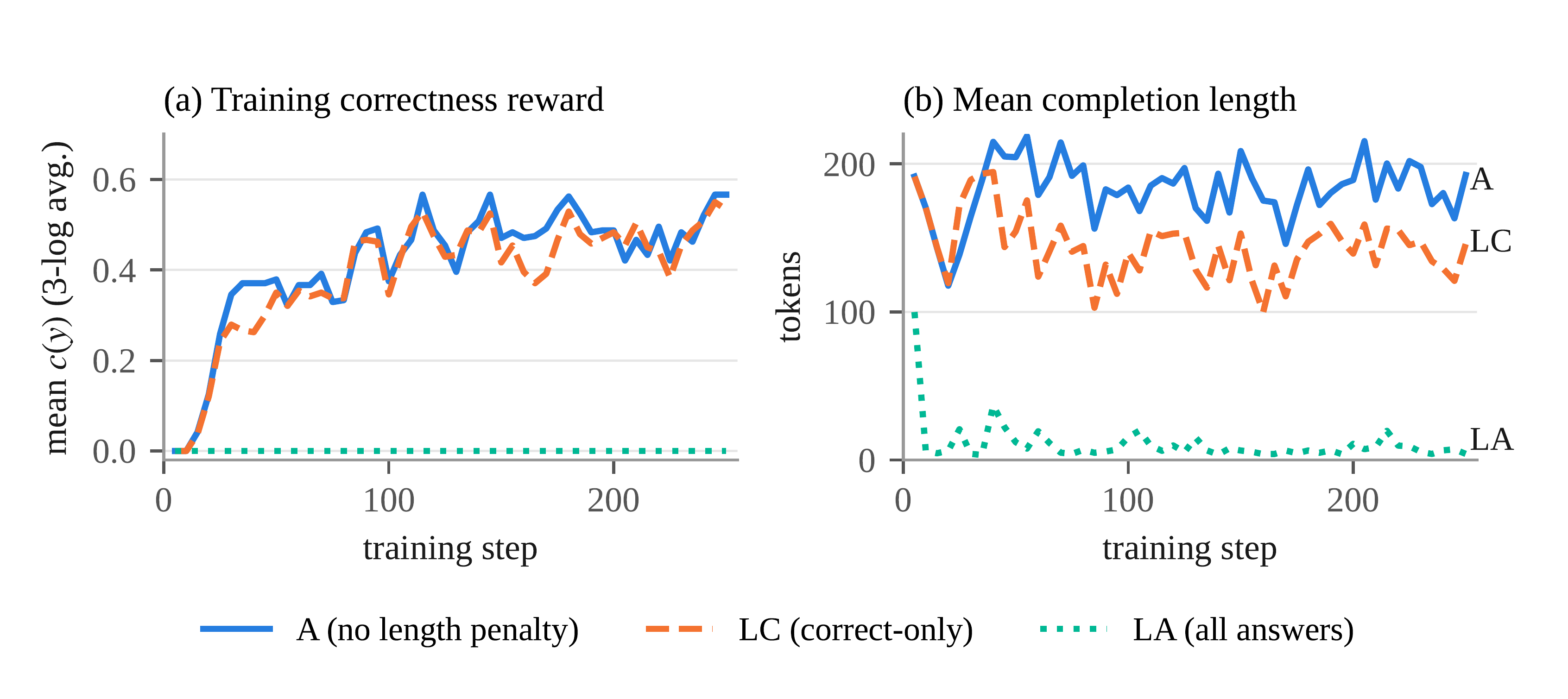}\caption{Training curves from the GRPO logs, with one point per 5 steps. Panel (a) shows the mean correctness reward of sampled completions. A and LC learn at a similar rate, while LA earns no correctness reward during the run. Panel (b) shows the mean completion length. LC settles shorter than A, while LA collapses within the first 10 steps.}\end{figure}
\section{Analysis}
\textbf{Why did the penalty on all answers collapse?} The following explanation is consistent with the training logs, although we did not test it with an intervention. GRPO computes each sample's advantage relative to the other samples drawn for the same prompt, so a reward term produces a gradient only if it differs across those samples. At the start of training the base model almost never used the \texttt{<answer>} tag, so the correctness reward was zero for every sample. In A and LC this left nothing to learn from. The training logs show that 100\% of groups had zero reward variance in the first 10 steps, and learning began only once some sample happened to produce a correct answer inside the tag. LC's penalty is multiplied by correctness, so it was also zero during this phase and could not push the model in any direction. In LA, however, the length term differed within almost every group from the very first step (only 10\% of groups had zero variance), so the only available signal was that shorter is better. The model followed this signal down to answers of a few tokens before it ever discovered the correctness reward. Once its outputs contain no reasoning and no tag, the model rarely if ever samples a correct answer inside the tag, so the collapse reinforces itself, and LA never recovered during the observed run. Length penalties that ignore correctness are therefore most dangerous exactly when the task reward is sparse at the start of training.

\textbf{Reward increases without task improvement.} For each arm we count the test problems on which the trained model's output scores higher under that arm's own reward than the base model's output, even though correctness did not improve. For A and LC there are no such problems, because every reward increase on the test set came with a correct answer. For LA, 492 of the 500 outputs earned a higher reward without improving strict correctness. Replacing a long, wrong, untagged answer (whose reward lies between $-$0.3 and 0, depending on its length) with a wrong answer of three tokens (whose reward is close to 0) raises the reward without solving anything. This is a clean instance of reward hacking, in which the proxy reward improves while the true objective gets worse.

\begin{table}[!htbp]\centering\small\setlength{\tabcolsep}{4pt}
\caption{Lenient accuracy and mean output tokens by difficulty, where difficulty is the number of lines in the reference solution.}
\begin{tabular}{rrrrrrrrrr}\toprule
&&\multicolumn{4}{c}{Lenient accuracy}&\multicolumn{4}{c}{Mean tokens}\\\cmidrule(lr){3-6}\cmidrule(lr){7-10} Steps & $n$ & Base & A & LC & LA & Base & A & LC & LA\\\midrule
2 & 141 & 0.574 & 0.681 & 0.631 & 0.057 & 164 & 134 & 100 & 3\\
3 & 131 & 0.366 & 0.405 & 0.504 & 0.015 & 211 & 174 & 125 & 3\\
4 & 120 & 0.292 & 0.350 & 0.275 & 0.042 & 229 & 208 & 149 & 3\\
5+ & 108 & 0.204 & 0.259 & 0.306 & 0.000 & 248 & 240 & 188 & 3\\
\bottomrule\end{tabular}
\end{table}
\textbf{Where does shortening help or hurt?} Table 5 breaks the results down by difficulty. LC cuts 22 to 28\% of A's tokens at every difficulty level, and it still writes longer solutions for harder problems (100 tokens on problems with two steps compared with 188 on problems with five or more steps). The penalty therefore compresses reasoning rather than removing it. LC's accuracy relative to A does not follow a consistent pattern. It is lower on problems with two and four steps (by 5.0 and 7.5 points) and higher on problems with three steps and with five or more steps (by 9.9 and 4.7 points). With only 108 to 141 problems per group, differences of this size are within noise, so we find no evidence that the penalty hurts harder problems more.

\textbf{Where LC and A disagree.} LC and A disagree on 109 test problems under strict scoring. On 58 of them only LC is right, and on 51 only A is right. Table 6 shows the two shortest problems in each direction. In both directions, most of the disagreements we inspected come from misreading the problem, such as dropping or misusing one quantity, rather than from arithmetic slips. They also do not come only from LC's shorter style. On the sprint problem, for example, LC's solution of 47 tokens is right, while A's solution of 104 tokens ignores the phrase ``3 times a week.'' When LC is wrong, its reasoning is sometimes garbled, as in the walking problem, and sometimes correct but missing the answer tag, as in the problem about Ali's money, which costs strict accuracy but not lenient accuracy. These are a handful of examples rather than a systematically coded sample, so we use them to illustrate the kinds of errors and not to estimate how often each one occurs.

\begin{table}[!htbp]\footnotesize
\caption{Test problems on which A and LC disagree under strict scoring. Outputs are abridged and token counts are given in brackets. The two shortest problems of each kind are shown.}
\begin{tabularx}{\linewidth}{@{}p{.27\linewidth}XX@{}}\toprule
Problem (reference)&A (no length penalty)&LC (penalty on correct answers only)\\\midrule
\multicolumn{3}{l}{\textbf{A wrong, LC right}}\\
3 sprints, 3 times a week, 60 m each. Meters per week? (540) & ``Since he runs 3 sprints per week . . . 60 $\times$ 3 = 180'' 180 [104] & ``3 $\times$ 3 = 9 sprints a week. So he runs 9 $\times$ 60 = 540'' 540 [47]\\[3pt]
Two girls each get 1/6 of 24 L and a boy gets 6 L. How much is left? (10) & Gives the girls 8 L and forgets the boy, ``24 $-$ 8 = 16'' 16 [118] & ``8 + 6 = 14 . . . 24 $-$ 14 = 10'' 10 [132]\\[3pt]
\multicolumn{3}{l}{\textbf{A right, LC wrong}}\\
Ali had \$21 and Leila gave him half of her \$100. How much now? (71) & ``21 + 50 = 71'' 71 [65] & ``\$21 + \$50 = \$71. Therefore, the answer is 71.'' No tag, so wrong under strict scoring [42]\\[3pt]
Walks 20 miles a day, 10 on weekend days. Miles per week? (120) & 5 weekdays $\times$ 20 + 2 weekend days $\times$ 10 120 [261] & ``20 miles a day, which is 7 days a week (Monday to Friday) . . . 20 $\times$ 2 = 40'' 40 [90]\\[3pt]
\bottomrule\end{tabularx}\end{table}
\textbf{A reward component that never fired.} None of the models uses \texttt{<think>} tags. The trained models write ordinary prose and append the answer tag at the end (Table 6), while the untrained model writes numbered markdown steps with no tags at all. This explains why the strict format reward almost never fired. Across all logged training steps its mean was 0 for A and LA and at most 0.0025 for LC, and no evaluated output matched the format. Because GRPO advantages are standardized within a group, a component that is constant across all samples contributes no gradient, so all three arms were effectively trained on correctness plus their length term only. A reward component can be precisely specified and sensibly weighted and still provide no signal if the starting policy never satisfies it.

\section{Discussion and Limitations}
Our results point to a simple rule for length penalties, which is to penalize length only when the answer is already right. Applying the penalty only to correct answers keeps it from ever making a wrong answer more attractive, and it also delays the penalty until the model has found the task reward. The penalty on all answers did not fail because 0.3 is a large weight, since a maximally long correct answer still earns 0.7 given that the format bonus almost never fired. According to our reading of the logs, it failed because of timing, as it was the only signal at the start of training. A model that already follows the answer format, or one that is first finetuned on formatted solutions, might degrade more gradually under the same penalty. The size of LA's collapse is therefore specific to our starting conditions, while the direction of the incentive is not.

\textbf{Limitations.}
\begin{itemize}
\item \textbf{Single seed.} Each arm was trained with one seed (42). A full rerun with that seed reproduced every number exactly, so the results are deterministic, but variation across seeds is untested. The accuracy differences between LC and A (1.4 points strict and 0.4 points lenient) should be read as showing no measurable cost rather than an improvement, and a different seed could shift them by a few points. The reduction in length, on the other hand, is large and consistent throughout training.
\item \textbf{Hidden length pressure from truncation.} Outputs cut off at 320 tokens lose their answer, so even A is mildly pushed toward shorter outputs. Lenient accuracy may also underestimate the base model, whose outputs average 210 tokens, because some of them are likely cut off before the final answer.
\item \textbf{Inactive format reward.} The strict format term almost never fired (its mean was 0 for A and LA and at most 0.0025 for LC), so our conclusions concern correctness plus length only.
\item \textbf{A metric added after seeing the data.} We added lenient accuracy after seeing the base model's outputs. We report it alongside the predefined strict accuracy, and the comparison between LC and A holds under both.
\item \textbf{Scale.} We use a model with 0.5B parameters, LoRA instead of full finetuning, 250 training steps (covering 500 of the 7,273 training problems), a single penalty strength ($\lambda$ = 0.3) and 500 of the 1,319 test problems.
\item \textbf{Length measure.} The penalty counts words, while cost is measured in tokens. The two are closely related but not identical.
\end{itemize}
\section{Conclusion}
We asked whether a length penalty can make reasoning trained with GRPO shorter without hurting accuracy, and whether it matters which answers the penalty applies to. By writing down before training which completions each reward prefers, we predicted that penalizing every answer would reward short guesses, while penalizing only correct answers would not. Training confirmed this prediction, and more sharply than we expected. The penalty on correct answers cut output length by 26\% with similar observed accuracy. Under the penalty on all answers, the mean training completion length fell from 191 to 6 tokens within ten steps, and the final model averaged 3 tokens on the test set, raising its reward while its lenient accuracy fell to 3\%. The main lesson for reward design is to penalize length only when the answer is already right, and to check early in training that every reward term actually varies within a group. More broadly, our results show that the details of a reward function, including when each component applies and whether it varies at all within a sampled group, can matter as much as its intended purpose.

\end{document}